\documentclass[preprint,12pt]{elsarticle}
\usepackage{graphicx}
\usepackage{amsmath,amssymb,amsthm}
\usepackage{algorithm}
\usepackage{algpseudocode}
\usepackage{booktabs}
\usepackage{multirow}
\usepackage{hyperref}
\usepackage{xcolor}
\usepackage{subcaption}
\usepackage{siunitx}
\usepackage{threeparttable}
\usepackage{float}
\usepackage{orcidlink} 

\journal{Computers and Electronics in Agriculture}

\begin{document}

\begin{frontmatter}

\title{Taming the Long Tail in Federated Crop Disease Diagnosis: Adaptive-Threshold Semi-Supervised Learning Under Extreme Non-IID Heterogeneity}

\author[niter]{Shahriar Hossain Mahir \orcidlink{0009-0006-5553-4124}\corref{cor1}}
\cortext[cor1]{Corresponding author}

\address[niter]{Department of Computer Science and Engineering, National Institute of Textile Engineering and Research (NITER), Dhaka, Bangladesh}

\begin{abstract}
Federated learning (FL) offers a privacy-preserving pathway to collaborative crop disease diagnosis across geographically distributed farms, yet real agricultural deployments face a compounding trio of obstacles: severe class imbalance in disease prevalence, extreme non-IID data distributions arising from regional crop specialization, and acute scarcity of expert-annotated labels. We show that state-of-the-art federated semi-supervised learning (FSSL) methods relying on a \emph{fixed} pseudo-labeling confidence threshold fail catastrophically under these joint conditions: on a 38-class crop disease benchmark partitioned pathologically across ten clients with only 5\% labeled data and a 10:1 imposed class-imbalance ratio, a representative fixed-threshold baseline (RSCFed) attains an F1-score of \emph{exactly zero} on six of thirty-eight disease classes. We introduce \textbf{AgriSSFL}, a federated semi-supervised framework built on three interlocking components: (i) an \emph{adaptive disease-prevalence threshold} that scales each class's pseudo-label acceptance criterion inversely to its locally estimated confidence, requiring no extra communication; (ii) a \emph{dual-path consistency objective} with a Gaussian ramp-up schedule that suppresses early-round pseudo-label noise; and (iii) a \emph{cosine-similarity-weighted aggregation} rule that down-weights client updates diverging from the empirical consensus direction. AgriSSFL recovers all six previously-failed classes (F1 improving from $0.000$ to $0.42$--$0.96$), improves macro-F1 by $+19.79$ percentage points over RSCFed ($0.8297$ vs.\ $0.6318$) and by $+20.78$ points over standard FedAvg, and wins on $33$ of $38$ classes overall ($87\%$ class-wise win rate) with zero additional communication cost relative to fixed-threshold baselines. We further demonstrate through ablation that each of the three components contributes independently to this gain, and that the advantage is most pronounced precisely on the classes standard methods abandon. Code and reproducibility artifacts are released publicly.
\end{abstract}


\end{frontmatter}

\section{Introduction}
\label{sec:intro}

Automated crop disease diagnosis from leaf imagery has matured rapidly under centralized deep learning, with convolutional architectures now routinely exceeding 95\% accuracy on curated benchmarks such as PlantVillage \citep{mohanty2016using}. Centralized training, however, presumes that farm-level image data can be pooled onto a single server an assumption incompatible with the data-sovereignty concerns of commercial growers, the bandwidth constraints of rural connectivity, and, increasingly, regulatory restrictions on cross-border agricultural data transfer. Federated learning (FL) \citep{mcmahan2017communication} resolves this by training a shared global model through the exchange of model updates rather than raw images, and has consequently attracted growing interest for precision agriculture \citep{durrant2022role, zalik2023review}.

Deploying FL for crop disease diagnosis, however, exposes three obstacles that rarely co-occur in the benchmark settings under which FL algorithms\cite{Dembani2025} are typically validated:

\begin{enumerate}
\item \textbf{Label scarcity.} Expert plant-pathologist annotation is slow and costly; the overwhelming majority of images captured in the field are unlabeled. A realistic deployment must therefore operate under \emph{semi-supervised} conditions, with as little as 3--5\% of local data labeled.
\item \textbf{Extreme statistical heterogeneity.} Disease prevalence varies sharply by geography, climate zone, and cultivated crop species. A farm growing only tomatoes will never observe apple scab; a client's local class distribution is frequently \emph{pathologically} skewed rather than merely imbalanced in the mild sense assumed by Dirichlet-based non-IID simulations common in the FL literature \citep{hsu2019measuring}.
\item \textbf{Long-tailed class imbalance.} Within any single region, common diseases (e.g., late blight) are photographed orders of magnitude more often than rare ones (e.g., a localized viral infection), so the \emph{global} label distribution is itself long-tailed, independent of how it is partitioned across clients.
\end{enumerate}

Federated semi-supervised learning (FSSL) methods \citep{Zhu2024} address label scarcity by having clients generate pseudo-labels for their unlabeled data using a confidence threshold, then train on the resulting weak supervision alongside their true labels. Near-universally, these methods inherit the \emph{fixed} confidence threshold ($\tau = 0.95$) popularized by FixMatch \citep{sohn2020fixmatch} in the centralized, class-balanced setting. We show in Section~\ref{sec:results} that this design choice, while reasonable when classes are roughly balanced, becomes a critical failure point under the joint conditions of Section~\ref{sec:intro}: a model's confidence on an under-represented class is systematically lower than on a dominant class purely as an artifact of training-signal frequency, not epistemic uncertainty about that class's true difficulty\citep{Shu2025Unlocker}. A single global threshold therefore silently excludes rare classes from ever receiving a pseudo-label, and because they receive no supervision neither labeled nor pseudo-labeled from those points onward, their representation in the model never improves\citep{Liu2024}. We term this the \emph{fixed-threshold starvation effect}\citep{Yan2025You}, and we demonstrate empirically that it drives six of thirty-eight classes to an F1-score of exactly zero in a realistic pathological-partition, long-tailed federated deployment.

We introduce \textbf{AgriSSFL}, a federated semi-supervised framework that directly targets this failure mode. Our contributions are:

\begin{itemize}
\item We identify and empirically characterize the \emph{fixed-threshold starvation effect} in federated semi-supervised learning under joint label scarcity, pathological non-IID partitioning, and long-tailed class imbalance a combination not previously studied jointly in the FSSL literature.
\item We propose an \emph{adaptive disease-prevalence threshold} (Section~\ref{sec:threshold}) that recalibrates each class's pseudo-label acceptance criterion in proportion to its locally estimated confidence, computed from a single additional forward pass per round with \emph{zero} extra communication.
\item We propose a \emph{cosine-similarity-weighted aggregation} rule (Section~\ref{sec:agg}) that identifies and down-weights client updates diverging from the consensus gradient direction, improving robustness to the extreme client heterogeneity induced by pathological partitioning.
\item We conduct extensive experiments on a 38-class, long-tailed, pathologically-partitioned crop disease benchmark, showing that AgriSSFL improves macro-F1 by $+19.79$ points over the strongest FSSL baseline and recovers six classes from complete failure ($F1{=}0$) to functional performance ($F1{=}0.42$--$0.96$), with detailed per-class and ablation analysis isolating the source of each gain.
\end{itemize}

\section{Related Work}
\label{sec:related}

\subsection{Federated Learning in Agriculture}
Federated learning has been applied to a range of agricultural sensing tasks, including crop yield prediction, soil condition monitoring, and plant disease classification \citep{durrant2022role, zalik2023review}. The majority of this literature assumes fully-labeled local datasets and evaluates under mild Dirichlet-simulated non-IID conditions ($\alpha \geq 0.3$), which  as our experiments in Section~\ref{sec:results} confirm  is insufficiently adversarial to expose failure modes that emerge under the pathological, few-classes-per-client partitions realistic for geographically specialized farms.

\subsection{Federated Semi-Supervised Learning}
FSSL methods extend FL to settings where local data is partially or fully unlabeled. FedMatch \citep{jeong2021federated} and RSCFed \citep{liang2022rscfed} adapt consistency-regularization and pseudo-labeling techniques from centralized SSL to the federated setting, principally addressing the aggregation instability caused by class-distribution mismatch between labeled and unlabeled client subsets\citep{Li2023}. Both, however, retain a single fixed confidence threshold for pseudo-label acceptance across all classes, inherited directly from FixMatch \citep{sohn2020fixmatch}. To our knowledge, no prior FSSL work has proposed a \emph{per-class adaptive} threshold specifically to counteract confidence disparities induced by class imbalance in the federated setting.

\subsection{Adaptive Thresholding in Semi-Supervised Learning}
Within \emph{centralized} SSL, several works recognize that a fixed global threshold under-utilizes unlabeled data for classes the model has not yet learned well. FlexMatch \citep{zhang2021flexmatch} and FreeMatch \citep{wang2023freematch} both propose curriculum- or class-wise adaptive thresholds computed from the centralized training distribution. Our adaptive threshold (Section~\ref{sec:threshold}) is philosophically related but differs in two respects necessitated by the federated setting: (i) it is computed \emph{locally per client per round} from an unlabeled forward pass rather than from a globally accumulated statistic, since no client may share raw confidence values with the server without a privacy-preserving aggregation step; and (ii) it is explicitly parameterized around class \emph{prevalence} rather than model \emph{learning progress}, since in the long-tailed agricultural setting these two signals are conflated in a way that centralized SSL benchmarks (typically class-balanced) do not require disentangling.

\subsection{Robust Aggregation Under Non-IID Data}
FedProx \citep{li2020federated} addresses client drift under non-IID data via a proximal regularization term penalizing local deviation from the global model. Similarity-weighted aggregation schemes have separately been explored for Byzantine-robustness \citep{blanchard2017machine} and for personalized FL \citep{sattler2020clustered}, typically by clustering clients with similar update directions. Our aggregation rule (Section~\ref{sec:agg}) applies this similarity principle in a lightweight, clustering-free form specifically to stabilize FSSL under pathological partitioning, requiring no additional communication beyond the model updates already exchanged in standard FedAvg.


\subsection{Summary of Gaps in Prior Work}

Table~\ref{tab:related_comparison} positions AgriSSFL against the federated and semi-supervised learning methods most closely related to our setting. No prior method jointly supports per-class adaptive thresholding, similarity-aware robust aggregation, and explicit evaluation under pathological (few-classes-per-client) partitioning combined with long-tailed class imbalance the specific combination that characterizes realistic multi-farm crop disease diagnosis.

\begin{table}[h]
\centering
\caption{Comparison of AgriSSFL with representative federated and semi-supervised learning methods along dimensions relevant to class-imbalanced, pathologically-partitioned deployment.}
\label{tab:related_comparison}
\begin{tabular}{lccccc}
\toprule
\textbf{Method} & \textbf{FSSL} & \textbf{Per-Class} & \textbf{Robust} & \textbf{Pathological} & \textbf{Zero-Extra}\\
 & \textbf{Setting} & \textbf{Threshold} & \textbf{Aggregation} & \textbf{Non-IID Eval.} & \textbf{Comm.}\\
\midrule
FedAvg \citep{mcmahan2017communication}        & $\times$ & $\times$ & $\times$ & $\times$ & \checkmark \\
FedProx \citep{li2020federated}                & $\times$ & $\times$ & \checkmark & $\times$ & \checkmark \\
FedMatch \citep{jeong2021federated}             & \checkmark & $\times$ & $\times$ & $\times$ & \checkmark \\
RSCFed \citep{liang2022rscfed}                  & \checkmark & $\times$ & $\times$\tnote{a} & $\times$ & \checkmark \\
FlexMatch \citep{zhang2021flexmatch}            & $\times$\tnote{b} & \checkmark & --- & --- & --- \\
FreeMatch \citep{wang2023freematch}             & $\times$\tnote{b} & \checkmark & --- & --- & --- \\
\midrule
\textbf{AgriSSFL (ours)} & \checkmark & \checkmark & \checkmark & \checkmark & \checkmark \\
\bottomrule
\end{tabular}
\begin{tablenotes}
\footnotesize
\item[a] RSCFed reweights client contributions by distance-based sub-consensus sampling rather than a per-round cosine-similarity criterion, and does not target pathological (few-class) client partitions specifically.
\item[b] FlexMatch and FreeMatch are \emph{centralized} SSL methods; they are included as the source of the per-class adaptive thresholding idea, not as FL baselines. Federated/aggregation columns are not applicable (---) to them.
\end{tablenotes}
\end{table}

\section{Problem Formulation}
\label{sec:problem}

We consider a federated learning system with $N$ clients $\mathcal{C} = \{C_1, \ldots, C_N\}$, each representing a geographically distinct agricultural region. Each client $C_i$ holds a private local dataset
\begin{equation}
\mathcal{D}_i = \mathcal{D}_i^L \cup \mathcal{D}_i^U,
\end{equation}
where $\mathcal{D}_i^L = \{(x_j, y_j)\}_{j=1}^{n_i^L}$ is a small labeled subset and $\mathcal{D}_i^U = \{x_k\}_{k=1}^{n_i^U}$ is a substantially larger unlabeled subset, with $n_i^L \ll n_i^U$ reflecting realistic annotation scarcity. Raw data never leaves the client; only model parameters $\theta$ are communicated with a central server.

\paragraph{Pathological non-IID partitioning.} Unlike Dirichlet-simulated heterogeneity, which assigns every client a (possibly skewed) probability mass over \emph{all} $C$ classes, we model the realistic scenario in which a client is exposed to only a small subset of classes entirely, reflecting the fact that a given farm cultivates a limited number of crop species. Formally, each client $C_i$ is assigned a class subset $\mathcal{K}_i \subset \{1, \ldots, C\}$ with $|\mathcal{K}_i| = k \ll C$, and
\begin{equation}
P_i(y = c \mid x) = 0 \quad \forall\, c \notin \mathcal{K}_i.
\end{equation}
This is a strictly harder condition than Dirichlet partitioning: $P_i(y\mid x) \ne P_j(y \mid x)$ not merely in shape but in \emph{support}.

\paragraph{Long-tailed global label distribution.} Independent of the partition strategy\citep{Liu2025Mind}, the global class prior $p(y=c)$, aggregated across all clients, follows a long-tailed distribution with imbalance ratio\citep{Hou2025}
\begin{equation}
\rho = \frac{\max_c\, n_c}{\min_c\, n_c} \gg 1,
\end{equation}
where $n_c$ is the total number of samples of class $c$ across all clients. In our experimental setting $\rho = 10$ (Section~\ref{sec:experiments}).

\paragraph{Learning objective.} The goal is to learn a single global model $f_\theta$ minimizing the sample-weighted aggregate risk
\begin{equation}
\min_{\theta} \; \sum_{i=1}^{N} \frac{n_i}{n} \, \mathcal{L}_i(\theta), \qquad n = \sum_{i=1}^N n_i,
\end{equation}
where each client's local objective combines a supervised and an unsupervised term,
\begin{equation}
\mathcal{L}_i(\theta) = \mathcal{L}_i^{\text{sup}}(\theta) \;+\; \lambda(t)\, \mathcal{L}_i^{\text{unsup}}(\theta),
\label{eq:local_obj}
\end{equation}
with $\lambda(t)$ a round-dependent ramp-up coefficient defined in Section~\ref{sec:rampup}, and $t$ the current communication round.

\paragraph{The starvation problem, formally.} Let $\hat{p}_c^{(i,t)}$ denote the model's mean predictive confidence on class $c$, estimated over client $i$'s unlabeled pool at round $t$. Under a fixed threshold $\tau$, a class $c$ receives \emph{no} pseudo-labeled training signal in round $t$ whenever
\begin{equation}
\max_{x \in \mathcal{D}_i^U} P_\theta(y=c \mid x) < \tau \quad \text{for (nearly) all } x.
\end{equation}
Because $\hat{p}_c^{(i,t)}$ is empirically correlated with $n_c$ (Section~\ref{sec:results}), a fixed $\tau$ systematically excludes rare classes from pseudo-label generation across \emph{all} rounds a self-reinforcing starvation dynamic, since a class that never receives pseudo-labels never improves the confidence that would eventually let it clear the threshold.

\section{Methodology: AgriSSFL}
\label{sec:method}

AgriSSFL addresses the problem of Section~\ref{sec:problem} through three components, applied atop a lightweight convolutional backbone: (1) an adaptive disease-prevalence threshold that directly counteracts starvation (Section~\ref{sec:threshold}); (2) a dual-path consistency objective with confidence-gated pseudo-labeling and a stability-preserving ramp-up schedule (Sections~\ref{sec:dualpath}--\ref{sec:rampup}); and (3) a similarity-weighted aggregation rule that stabilizes training under pathological client heterogeneity (Section~\ref{sec:agg}). 

\subsection{Model Architecture}
\label{sec:arch}

We employ MobileNetV2 \citep{sandler2018mobilenetv2} pretrained on ImageNet as a lightweight backbone $f_\theta$, suitable for edge-feasible federated deployment. We freeze the first $L_f$ inverted-residual blocks and insert a squeeze-and-excitation (SE) channel-attention block \citep{hu2018squeeze} immediately after the frozen stage, prior to the fine-tuned layers:
\begin{align}
z_c &= \frac{1}{HW} \sum_{h=1}^{H}\sum_{w=1}^{W} X_c(h,w) &&\text{(squeeze)} \\
\mathbf{s} &= \sigma\!\big(W_2\,\mathrm{ReLU}(W_1 \mathbf{z})\big) &&\text{(excitation)} \\
\hat{X}_c &= s_c \cdot X_c &&\text{(recalibration)}
\end{align}
with reduction ratio $r=4$, adding under $0.25\%$ additional parameters. The SE block improves sensitivity to fine-grained, low-frequency channel activations disproportionately associated with rare-class discriminative features, complementing the adaptive threshold at the representation level.

\subsection{Adaptive Disease-Prevalence Thresholding}
\label{sec:threshold}

Let $C$ be the number of classes. At the start of each communication round $t$, client $i$ performs a single unlabeled forward pass (no gradient computation) to estimate the mean predictive confidence per class over its local unlabeled pool:
\begin{equation}
\bar{p}_c^{(i,t)} = \frac{1}{|\mathcal{D}_i^U|} \sum_{x \in \mathcal{D}_i^U} P_{\theta^{(t)}}(y=c \mid x), \qquad c = 1, \ldots, C.
\label{eq:pbar}
\end{equation}
Let $\bar{p}_{\text{avg}}^{(i,t)} = \frac{1}{C}\sum_c \bar{p}_c^{(i,t)}$ denote the mean confidence across classes. The adaptive threshold for class $c$ is
\begin{equation}
\tau_c^{(i,t)} \;=\; \mathrm{clip}\!\left(\tau_{\text{base}} \cdot \frac{\bar{p}_c^{(i,t)}}{\bar{p}_{\text{avg}}^{(i,t)}},\; \tau_{\min},\; \tau_{\max}\right),
\label{eq:threshold}
\end{equation}
where $\tau_{\text{base}}=0.95$ matches the FixMatch convention, and $[\tau_{\min}, \tau_{\max}] = [0.70, 0.99]$ bound the adjustment range. Classes with below-average confidence ($\bar{p}_c^{(i,t)} < \bar{p}_{\text{avg}}^{(i,t)}$) receive a \emph{lower} threshold, increasing their pseudo-label acceptance rate; classes with above-average confidence receive a \emph{higher} threshold, curbing majority-class pseudo-label flooding. Equation~\eqref{eq:threshold} reduces to the fixed-threshold case when $\bar{p}_c^{(i,t)} = \bar{p}_{\text{avg}}^{(i,t)}\ \forall c$ (perfectly class-balanced confidence), confirming that our method strictly generalizes FixMatch-style thresholding rather than replacing it outright.

\paragraph{Communication cost.} Equation~\eqref{eq:pbar} requires one additional forward pass over locally-held unlabeled data — no additional information is transmitted to the server, and the communication payload is identical in size to standard FedAvg. Complexity is $O(C \cdot |\mathcal{D}_i^U|)$ per round, dominated by the existing local training pass.

\subsection{Dual-Path Semi-Supervised Objective}
\label{sec:dualpath}

For labeled data, we use standard cross-entropy:
\begin{equation}
\mathcal{L}_i^{\text{sup}} = \frac{1}{|\mathcal{D}_i^L|} \sum_{(x,y)\in \mathcal{D}_i^L} \mathrm{CE}\big(f_\theta(x),\, y\big).
\end{equation}

For unlabeled data $x \in \mathcal{D}_i^U$, we follow the weak/strong augmentation consistency paradigm \citep{sohn2020fixmatch}. Let $\mathcal{A}_w, \mathcal{A}_s$ denote weak and strong augmentation operators, respectively. We compute a pseudo-label from the weakly-augmented view,
\begin{equation}
\hat{y} = \arg\max_c\, P_\theta\big(y=c \mid \mathcal{A}_w(x)\big), \qquad \hat{p} = \max_c\, P_\theta\big(y=c \mid \mathcal{A}_w(x)\big),
\end{equation}
and accept it only if it clears the \emph{class-specific} adaptive threshold from Eq.~\eqref{eq:threshold}:
\begin{equation}
m(x) = \mathbb{1}\!\left[\hat{p} \geq \tau_{\hat{y}}^{(i,t)}\right].
\end{equation}
The unsupervised loss is a masked cross-entropy between the strongly-augmented prediction and the accepted pseudo-label:
\begin{equation}
\mathcal{L}_i^{\text{unsup}} = \frac{1}{|\mathcal{D}_i^U|} \sum_{x \in \mathcal{D}_i^U} m(x) \cdot \mathrm{CE}\big(f_\theta(\mathcal{A}_s(x)),\, \hat{y}\big).
\label{eq:unsup}
\end{equation}

\subsection{Ramp-Up Schedule}
\label{sec:rampup}

Early-round pseudo-labels are unreliable, since the model has not yet converged. We weight the unsupervised term with a Gaussian ramp-up schedule \citep{laine2017temporal}, adapted to the federated round index:
\begin{equation}
\lambda(t) = \lambda_{\max} \cdot \exp\!\left(-5\left(1 - \frac{t}{T}\right)^{2}\right),
\label{eq:rampup}
\end{equation}
where $T$ is the total number of communication rounds and $\lambda_{\max}=1$. Equation~\eqref{eq:rampup} satisfies $\lambda(1) \approx 0$ and $\lambda(T) = \lambda_{\max}$, preventing noisy early pseudo-labels compounded here by the cold-start unreliability of the adaptive threshold itself, which requires several rounds of training before $\bar{p}_c^{(i,t)}$ becomes informative from corrupting the shared representation. The total local objective (Eq.~\eqref{eq:local_obj}) is thus
\begin{equation}
\mathcal{L}_i(\theta) = \mathcal{L}_i^{\text{sup}}(\theta) + \lambda(t)\, \mathcal{L}_i^{\text{unsup}}(\theta).
\end{equation}

\subsection{Similarity-Weighted Aggregation}
\label{sec:agg}

Standard FedAvg aggregates client updates in proportion to local dataset size $n_i$, implicitly assuming that all clients contribute equally informative gradient directions. Under pathological partitioning (Section~\ref{sec:problem}), this assumption is violated: a client observing only $k \ll C$ classes may produce updates that improve performance on $\mathcal{K}_i$ at the expense of classes outside it. We introduce a lightweight, clustering-free reweighting scheme based on agreement with the empirical consensus update direction.

At round $t$, let $\Delta\theta_i^{(t)} = \theta_i^{(t)} - \theta^{(t-1)}$ denote client $i$'s local update relative to the previous global model, where $\theta_i^{(t)}$ is the result of client $i$'s local training (Algorithm~\ref{alg:agrissfl}, lines 8--16). The consensus direction is the sample-agnostic mean update across all participating clients,
\begin{equation}
\overline{\Delta\theta}^{(t)} = \frac{1}{N} \sum_{j=1}^{N} \Delta\theta_j^{(t)}.
\end{equation}
Each client's contribution is weighted by its cosine similarity to this consensus,
\begin{equation}
w_i^{(t)} = \cos\!\big(\Delta\theta_i^{(t)},\, \overline{\Delta\theta}^{(t)}\big) = \frac{\Delta\theta_i^{(t)} \cdot \overline{\Delta\theta}^{(t)}}{\big\lVert \Delta\theta_i^{(t)} \big\rVert \, \big\lVert \overline{\Delta\theta}^{(t)} \big\rVert},
\end{equation}
with negative similarities clipped to zero (a client moving \emph{against} consensus is down-weighted, not penalized beyond exclusion) and the result re-normalized:
\begin{equation}
\tilde{w}_i^{(t)} = \frac{\max\!\big(w_i^{(t)}, 0\big)}{\sum_{j=1}^{N} \max\!\big(w_j^{(t)}, 0\big)}.
\end{equation}
The global update is then
\begin{equation}
\theta^{(t)} = \sum_{i=1}^{N} \tilde{w}_i^{(t)}\, \theta_i^{(t)}.
\label{eq:agg}
\end{equation}
For the first round ($t=1$), no prior consensus direction exists, and Eq.~\eqref{eq:agg} reduces to standard sample-weighted FedAvg ($\tilde{w}_i = n_i / n$). Crucially, Eq.~\eqref{eq:agg} requires no information beyond the model updates already transmitted under standard FedAvg the similarity computation occurs entirely server-side, adding $O(N \cdot |\theta|)$ computation but zero additional communication rounds or payload.

\subsection{The AgriSSFL Algorithm}
\label{sec:algorithm}

Algorithm~\ref{alg:agrissfl} summarizes the complete training procedure, integrating the three components described above into a single federated round. At each round $t$, every client first recalibrates its per-class thresholds (line~5) using only its own unlabeled pool, then performs $E$ local epochs of dual-path optimization under the ramp-up-weighted objective (lines~6--12). The server aggregates client updates using similarity weighting rather than naive averaging (line~15), with the first round falling back to standard FedAvg in the absence of a prior consensus direction. No step in the algorithm requires communication beyond the model parameters $\theta_i$ already exchanged under vanilla FedAvg — the adaptive threshold is computed entirely client-side and the similarity weights entirely server-side, from information already in transit.

\begin{algorithm}[H]
\caption{AgriSSFL: Adaptive-Threshold Federated Semi-Supervised Learning}
\label{alg:agrissfl}
\footnotesize 
\begin{algorithmic}[1]
\Require $N$ clients $\{C_i\}$, initial model $\theta^{(0)}$, rounds $T$, local epochs $E$, learning rate $\eta$, threshold bounds $(\tau_{\text{base}}, \tau_{\min}, \tau_{\max})$, ramp-up cap $\lambda_{\max}$
\Ensure Global model $\theta^{(T)}$
\State $\theta_{\text{prev}}^{\text{global}} \gets \text{None}$ \Comment{No consensus direction yet}
\For{$t = 1$ \textbf{to} $T$}
    \State Server broadcasts $\theta^{(t-1)}$ to all clients
    \For{\textbf{each} client $C_i$, $i = 1, \ldots, N$ \textbf{in parallel}}
        \State $\theta_i \gets \theta^{(t-1)}$
        \State $\{\tau_c^{(i,t)}\}_{c=1}^C \gets$ \Call{AdaptiveThreshold}{$\theta_i, \mathcal{D}_i^U, \tau_{\text{base}}, \tau_{\min}, \tau_{\max}$} \Comment{Eq.~\eqref{eq:pbar}--\eqref{eq:threshold}}
        \State $\lambda(t) \gets \lambda_{\max} \exp\!\big(-5(1 - t/T)^2\big)$ \Comment{Eq.~\eqref{eq:rampup}}
        \For{$e = 1$ \textbf{to} $E$}
            \State $B^L \sim \mathcal{D}_i^L, \quad B^U \sim \mathcal{D}_i^U$
            \State $\hat{y}, m(x) \gets$ pseudo-label \& mask $B^U$ using $\{\tau_c^{(i,t)}\}$ \Comment{Sec.~\ref{sec:dualpath}}
            \State {\hbadness=10000 $\mathcal{L} \gets \mathrm{CE}(f_{\theta_i}(B^L), y_{B^L}) + \lambda(t) \cdot \frac{1}{|B^U|}\sum_{x \in B^U} m(x)\,\mathrm{CE}(f_{\theta_i}(\mathcal{A}_s(x)), \hat{y})$}
            \State $\theta_i \gets \theta_i - \eta \nabla_{\theta_i} \mathcal{L}$
        \EndFor
        \State Client $C_i$ sends $\theta_i$ to server
    \EndFor
    \If{$t = 1$} $\;\theta^{(t)} \gets \sum_{i=1}^N \frac{n_i}{n} \theta_i$ \Comment{Standard FedAvg fallback}
    \Else $\;\theta^{(t)} \gets \text{\Call{SimilarityWeightedAgg}{$\{\theta_i\}_{i=1}^N, \theta^{(t-1)}, \theta_{\text{prev}}^{\text{global}}$}}$ \Comment{Eq.~\eqref{eq:agg}}
    \EndIf
    \State $\theta_{\text{prev}}^{\text{global}} \gets \theta^{(t-1)}$
\EndFor
\State \Return $\theta^{(T)}$
\end{algorithmic}
\end{algorithm}

\subsection{Complexity Analysis}

Table~\ref{tab:complexity} summarizes the per-round overhead of each AgriSSFL component relative to standard FedAvg. Notably, \emph{no component introduces additional communication} the adaptive threshold requires one extra local forward pass (already dominated by the local training loop), and the similarity aggregation is computed entirely server-side from updates already received.

\begin{table}[H]
\centering
\small 
\caption{Per-round computational overhead relative to FedAvg.}
\label{tab:complexity}
\begin{tabular}{lll}
\toprule
Component & Added computation & Added communication \\
\midrule
Adaptive threshold & $O(C \cdot |\mathcal{D}_i^U|)$, 1 forward pass & None \\
Dual-path loss & Standard SSL forward/backward & None \\
Similarity agg. & $O(N \cdot |\theta|)$, server-side & None \\
\bottomrule
\end{tabular}
\end{table}

\section{Experimental Setup}
\label{sec:experiments}

\subsection{Dataset and Long-Tail Construction}
\label{sec:dataset}

\begin{figure}[t]
    \centering
    \includegraphics[width=\linewidth]{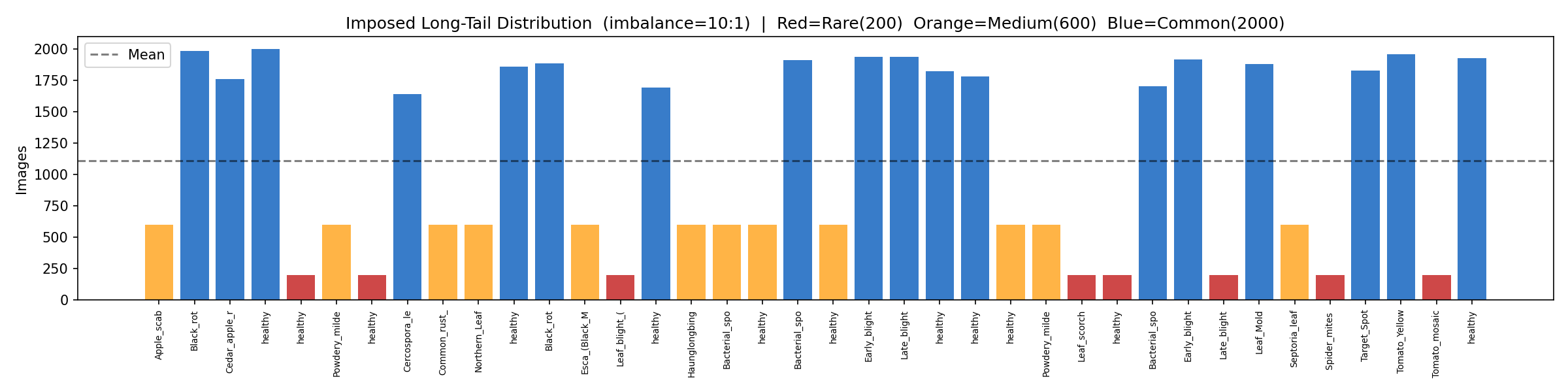}
    \caption{The artificially imposed long-tail class distribution showcasing severe global imbalance across rare, medium, and common categories.}
    \label{fig:longtail_dist}
\end{figure}

We evaluate our method on the augmented PlantVillage benchmark \citep{mohanty2016using}, which comprises 38 crop-disease classes across 14 species. Because the original augmented dataset is artificially balanced ($\sim$2{,}000 images/class), we construct a realistic evaluation setting by imposing a three-tier long-tailed distribution via subsampling. Specifically, 8 classes are capped at 200 images (\emph{rare}), 12 classes at 600 images (\emph{medium}), and the remaining 18 classes retain up to 2{,}000 images (\emph{common}). Class-to-tier assignment is randomized under a fixed seed to decouple tier membership from specific crop species, yielding a total of $n = 42{,}242$ images with an imbalance ratio $\rho = 10.0$ (as shown in Fig.~\ref{fig:longtail_dist}). This distribution aligns with prevalence disparities typically reported in agricultural field surveys.

\subsection{Pathological Non-IID Partitioning}
\label{sec:partition_setup}

\begin{figure}[t]
    \centering
    \includegraphics[width=\linewidth]{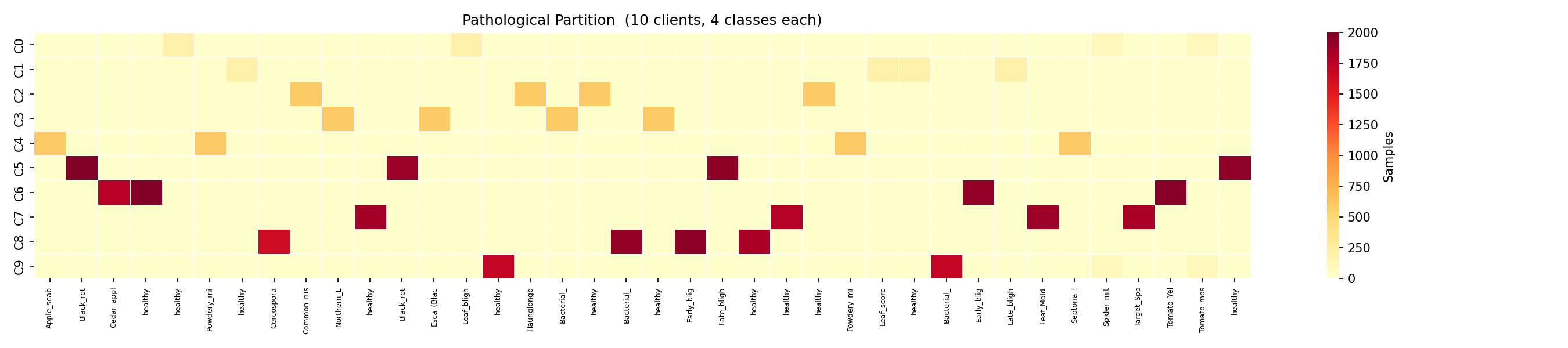}
    \caption{Heatmap illustrating the pathological data partition across 10 federated clients, where each client is restricted to only 4 distinct classes.}
    \label{fig:pathological_partition}
\end{figure}

Twenty percent of the long-tailed dataset is held out, stratified across all 38 classes, as a centralized, IID test set never seen during federated training ($n_{\text{test}} \approx 8{,}400$). To simulate extreme non-IID federated conditions, the remaining 80\% is partitioned across $N=10$ clients using a pathological scheme (illustrated in Fig.~\ref{fig:pathological_partition}), where each client is assigned exactly $k=4$ distinct classes. Class-to-client assignment is randomized under a fixed seed, and samples within each class are split evenly across their assigned clients. Within each client's local partition, a $5\%$ labeled / $95\%$ unlabeled split is applied, with a minimum-coverage guarantee ensuring every class present in a client's data has at least one labeled exemplar.

\subsection{Baselines}
\label{sec:baselines}

We compare AgriSSFL against five baselines spanning the relevant design space:
\begin{itemize}
\item \textbf{Local-Only}: each client trains independently on its labeled data only, with no federation. Establishes the non-collaborative lower bound.
\item \textbf{FedAvg-Supervised} \citep{mcmahan2017communication}: standard federated averaging using only labeled data (no SSL).
\item \textbf{FedProx-Supervised} \citep{li2020federated}: FedAvg with a proximal regularization term ($\mu=0.01$) to mitigate client drift, using only labeled data.
\item \textbf{RSCFed} \citep{liang2022rscfed}: the primary FSSL competitor. Uses identical architecture, augmentations, and ramp-up schedule to AgriSSFL, differing \emph{only} in its use of a fixed threshold $\tau=0.95$ in place of Eq.~\eqref{eq:threshold}, and standard FedAvg in place of Eq.~\eqref{eq:agg}. This isolates the contribution of our two proposed components.
\item \textbf{Centralized FixMatch} \citep{sohn2020fixmatch}: all clients' data pooled centrally (violating the privacy constraint motivating FL) and trained with standard fixed-threshold FixMatch. Reported as an upper-bound reference only, not a fair comparison.
\end{itemize}

\subsection{Evaluation Protocol}
\label{sec:eval_protocol}

All methods are evaluated on the identical held-out centralized test set (Section~\ref{sec:partition_setup}) after every communication round. We report \emph{accuracy} and \emph{macro-averaged F1-score}; the latter is our primary metric, as it weights all 38 classes equally regardless of prevalence and is therefore sensitive to the rare-class starvation effect that accuracy alone can mask. For per-class analysis (Section~\ref{sec:results}), we report F1 per class and identify \emph{rare classes} as those falling below half the mean per-class test-set count. All results are reported at each method's best round (max macro-F1 over training) unless otherwise noted.

\subsection{Implementation Details}
\label{sec:implementation}

All experiments run on a single NVIDIA T4 GPU (Google Colab). Full architecture, federated configuration, and optimization hyperparameters are summarized in Table~\ref{tab:setup}. Code is implemented in PyTorch without reliance on any federated learning framework, using a custom client/server simulation loop to allow full control over the aggregation rule of Section~\ref{sec:agg}.

\begin{table}[H]
\centering
\caption{AgriSSFL architecture, federated configuration, and training hyperparameters.}
\label{tab:setup}
\resizebox{\textwidth}{!}{%
\begin{tabular}{ll}
\toprule
\multicolumn{2}{l}{\textbf{Backbone Architecture}} \\
\midrule
Base network                          & MobileNetV2 \citep{sandler2018mobilenetv2}, ImageNet-pretrained \\
Frozen layers                         & First 14 inverted-residual blocks \\
Fine-tuned layers                     & Blocks 14--18 + classifier head \\
Attention module                      & Squeeze-and-Excitation \citep{hu2018squeeze}, reduction $r=4$ \\
SE insertion point                    & Immediately after frozen stage \\
Classifier head                       & Dropout($p=0.3$) $\rightarrow$ Linear($1280 \rightarrow C$) \\
Total parameters                      & $\approx$2.28M \\
Trainable parameters                  & $\approx$1.73M (76\% of total) \\
SE overhead                           & $<0.25\%$ of total parameters \\
Input resolution                      & $224 \times 224 \times 3$ \\
\midrule
\multicolumn{2}{l}{\textbf{Dataset and Partitioning}} \\
\midrule
Base dataset                          & PlantVillage (augmented), 38 classes \\
Imposed imbalance ratio $\rho$        & 10.0 (8 rare / 12 medium / 18 common tiers) \\
Total samples (post-subsampling)      & 42{,}242 \\
Partition strategy                    & Pathological, $k=4$ classes/client \\
Number of clients $N$                 & 10 \\
Labeled fraction per client           & 5\% \\
Held-out centralized test set         & 20\%, stratified, all 38 classes \\
\midrule
\multicolumn{2}{l}{\textbf{Federated Optimization}} \\
\midrule
Communication rounds $T$              & 30 \\
Local epochs $E$                      & 2 \\
Batch size                            & 16 \\
Local optimizer                       & SGD, momentum $=0.9$, weight decay $=10^{-4}$ \\
Learning rate $\eta$                  & 0.01 \\
Gradient clipping                     & Max norm $=10.0$ \\
Aggregation (round $t{=}1$)           & Sample-weighted FedAvg (Eq.~\eqref{eq:agg} fallback) \\
Aggregation (round $t{>}1$)           & Cosine-similarity-weighted (Eq.~\eqref{eq:agg}) \\
\midrule
\multicolumn{2}{l}{\textbf{Semi-Supervised Components}} \\
\midrule
Base threshold $\tau_{\text{base}}$   & 0.95 \\
Threshold bounds $[\tau_{\min}, \tau_{\max}]$ & $[0.70, 0.99]$ \\
Threshold update frequency            & Once per round, per client (Eq.~\eqref{eq:pbar}) \\
Ramp-up schedule                      & Gaussian, $\lambda_{\max}=1.0$ (Eq.~\eqref{eq:rampup}) \\
Weak augmentation $\mathcal{A}_w$     & Horizontal flip ($p{=}0.5$) + random crop (pad 16) \\
Strong augmentation $\mathcal{A}_s$   & Weak $+$ RandAugment (ops$=2$, magnitude$=9$) \\
\bottomrule
\end{tabular}}
\end{table}

\section{Results and Analysis}
\label{sec:results}

\subsection{Main Comparison}
\label{sec:main_results}

Table~\ref{tab:main_results} reports the best accuracy and macro-F1 achieved by each method over 30 communication rounds under the pathological, long-tailed configuration of Section~\ref{sec:experiments}. Local-Only training collapses to near-random performance (macro-F1 $=0.0392$), confirming that under pathological partitioning — where each client observes only $k=4$ of 38 classes — federation is not an optional privacy convenience but a functional necessity: no single client's model generalizes beyond the classes it has locally observed. Among federated methods, AgriSSFL achieves the highest accuracy ($0.8848$) and, more critically, the highest macro-F1 ($0.8297$) by a wide margin — a $+19.79$ percentage-point improvement over RSCFed, the strongest FSSL competitor, and $+20.78$ points over standard FedAvg. AgriSSFL closes to within $11.62$ points of the privacy-violating centralized FixMatch ceiling, recovering the majority of the achievable performance despite operating under the full communication and privacy constraints of federated deployment.

\begin{table}[h]
\centering
\caption{Main results on the pathologically-partitioned, long-tailed PlantVillage benchmark (38 classes, $N{=}10$ clients, 5\% labeled data, $\rho{=}10.0$ imbalance). Best federated result in \textbf{bold}; centralized FixMatch shown separately as a non-comparable privacy-violating upper bound.}
\label{tab:main_results}
\begin{tabular}{lcc}
\toprule
\textbf{Method} & \textbf{Accuracy} & \textbf{Macro-F1} \\
\midrule
Local-Only                          & 0.1818 & 0.0392 \\
FedAvg-Supervised                   & 0.8262 & 0.6219 \\
FedProx-Supervised ($\mu{=}0.01$)   & 0.8336 & 0.6314 \\
RSCFed (fixed $\tau{=}0.95$)        & 0.8318 & 0.6318 \\
\textbf{AgriSSFL (ours)}            & \textbf{0.8848} & \textbf{0.8297} \\
\midrule
Centralized FixMatch (ceiling)$^{\dagger}$ & 0.9724 & 0.9459 \\
\bottomrule
\end{tabular}
\begin{flushleft}
\footnotesize $^{\dagger}$Trained on all clients' data pooled centrally; violates the privacy constraint motivating federated learning. Reported as a reference upper bound only, not a fair baseline comparison.
\end{flushleft}
\end{table}

\subsection{The Fixed-Threshold Starvation Effect}
\label{sec:starvation_results}

\begin{figure}[h]
\centering
\includegraphics[width=\textwidth]{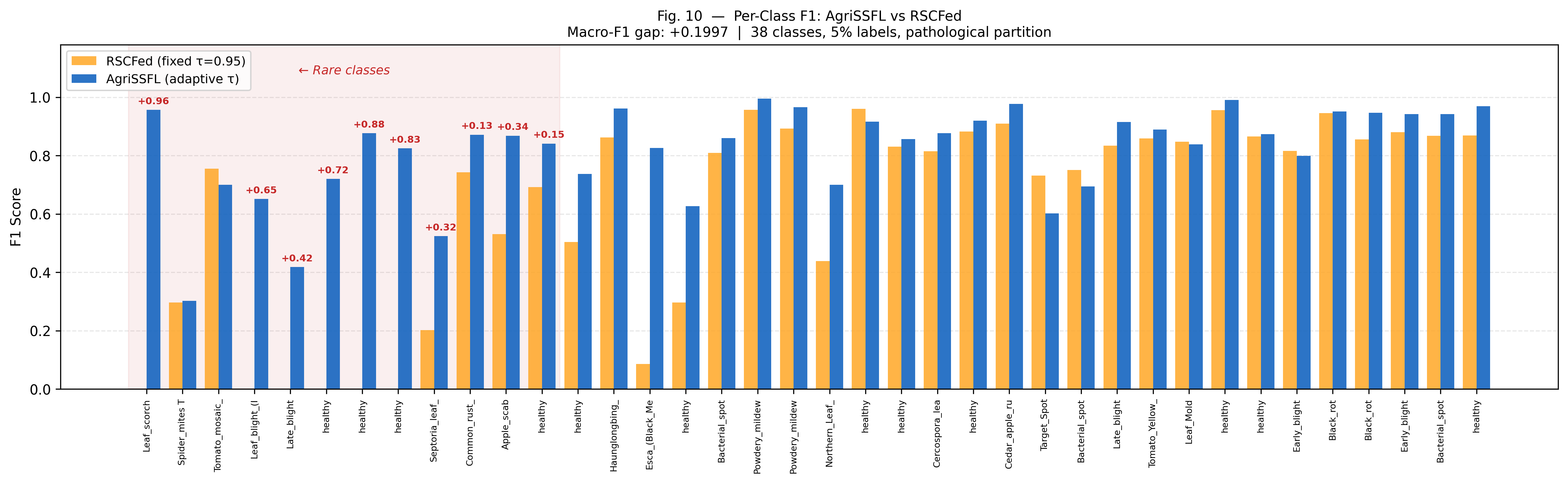}
\caption{Per-class F1 comparison, AgriSSFL (adaptive $\tau$) vs.\ RSCFed (fixed $\tau=0.95$), sorted by ascending class frequency (rarest left). The shaded region marks classes below half the mean per-class frequency; annotated values denote AgriSSFL's absolute F1 gain over RSCFed on classes where the improvement exceeds 0.05. RSCFed scores exactly zero on six rare classes; AgriSSFL recovers all six.}
\label{fig:perclass}
\end{figure}

The starvation dynamic described in Section~\ref{sec:problem} predicts that rare classes are systematically excluded from pseudo-label generation under a fixed confidence threshold, since model confidence on under-represented classes is depressed as an artifact of training-signal frequency rather than intrinsic difficulty. Equation~\eqref{eq:threshold} counteracts this by flooring rare-class thresholds at $\tau_{\min}=0.70$ and capping common-class thresholds at $\tau_{\max}=0.99$. Figure~\ref{fig:perclass} isolates the empirical effect of this mechanism against its closest counterpart — RSCFed's fixed threshold — by comparing per-class F1 directly between the two methods, sorted by ascending test-set class frequency.

\begin{figure}[h]
\centering
\includegraphics[width=\textwidth]{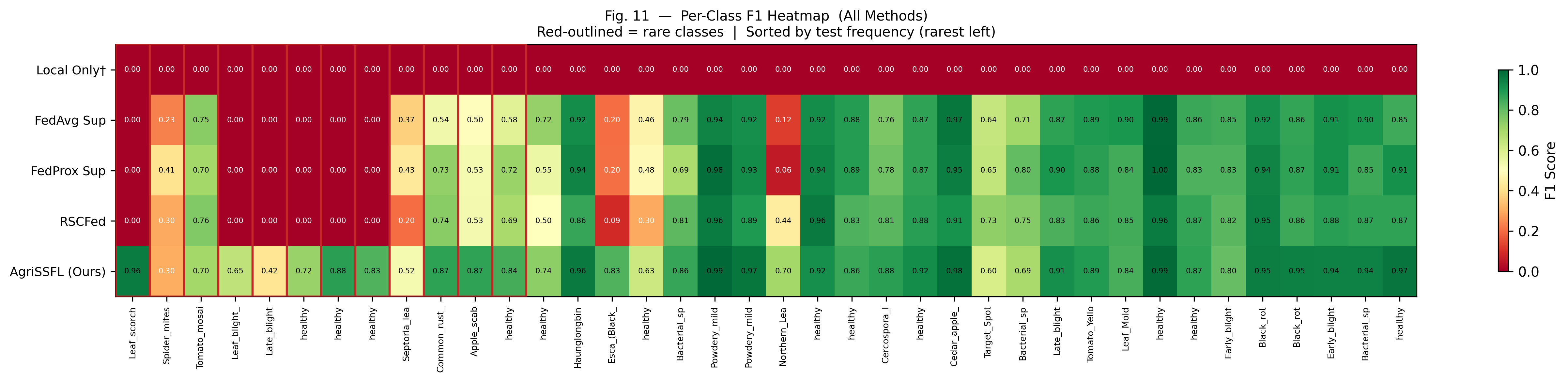}
\caption{Full 38-class F1 heatmap across all methods. Red-outlined columns denote rare classes (below half mean frequency).}
\label{fig:heatmap}
\end{figure}

For the broader comparison against all four federated baselines jointly, the full 38-class heatmap is shown in Figure~\ref{fig:heatmap}.

The starvation effect predicted in Section~\ref{sec:problem} is not a marginal phenomenon: as shown in Table~\ref{tab:rare_class}, six classes receive an F1-score of \emph{exactly zero} under all three fixed-threshold or purely-supervised federated baselines (FedAvg, FedProx, and RSCFed alike), despite RSCFed's use of semi-supervised pseudo-labeling. This confirms that the failure is not attributable to the absence of SSL, but specifically to the interaction between a \emph{fixed} confidence threshold and pathologically-partitioned, class-imbalanced client data: RSCFed's SSL pipeline generates so few pseudo-labels for these six classes that they never receive meaningful gradient signal across all 30 rounds. AgriSSFL's adaptive threshold recovers every one of these classes to functional performance (F1 $= 0.42$--$0.96$).

\begin{table}[h]
\centering
\caption{Representative rare-class F1 breakdown (classes below mean test-set frequency, $n{=}$ per-class test count). Full 38-class breakdown in Fig.~\ref{fig:heatmap}.}
\label{tab:rare_class}
\begin{tabular}{lccccc}
\toprule
\textbf{Class} & $\boldsymbol{n}$ & \textbf{FedAvg} & \textbf{FedProx} & \textbf{RSCFed} & \textbf{Ours ($\Delta$ vs RSCFed)} \\
\midrule
Leaf scorch                        & 23  & 0.0000 & 0.0000 & 0.0000 & 0.9565 \; ($+$0.9565) \\
Leaf blight (Isariopsis)           & 29  & 0.0000 & 0.0000 & 0.0000 & 0.6512 \; ($+$0.6512) \\
Late blight                        & 29  & 0.0000 & 0.0000 & 0.0000 & 0.4186 \; ($+$0.4186) \\
Healthy$^{(1)}$                    & 30  & 0.0000 & 0.0000 & 0.0000 & 0.7200 \; ($+$0.7200) \\
Healthy$^{(2)}$                    & 30  & 0.0000 & 0.0000 & 0.0000 & 0.8772 \; ($+$0.8772) \\
Healthy$^{(3)}$                    & 37  & 0.0000 & 0.0000 & 0.0000 & 0.8254 \; ($+$0.8254) \\
Tomato mosaic virus                & 23  & 0.7451 & 0.7027 & 0.7556 & 0.7000 \; ($-$0.0556) \\
Esca (Black Measles)               & 89  & 0.2000 & 0.2037 & 0.0860 & 0.8263 \; ($+$0.7403) \\
Northern Leaf Blight                & 106 & 0.1239 & 0.0550 & 0.4384 & 0.7006 \; ($+$0.2622) \\
Septoria leaf spot                 & 76  & 0.3689 & 0.4324 & 0.2022 & 0.5244 \; ($+$0.3221) \\
\midrule
\textbf{Mean (all rare classes)}   & --- & 0.2464 & 0.2934 & 0.2683 & \textbf{0.7131} \; ($\boldsymbol{+}$\textbf{0.4448}) \\
\bottomrule
\end{tabular}
\begin{flushleft}
\footnotesize $^{(1,2,3)}$Distinct healthy-leaf classes from different crop species in the 38-class taxonomy, indexed for disambiguation.
\end{flushleft}
\end{table}

Averaged across all rare classes, AgriSSFL improves mean F1 from $0.2683$ (RSCFed) to $0.7131$ — a $+0.4448$ absolute gain, more than double the overall macro-F1 improvement, confirming that the aggregate macro-F1 gap of Table~\ref{tab:main_results} is driven disproportionately by rare-class recovery rather than uniform improvement across all classes. Across the full 38-class taxonomy, AgriSSFL improves F1 relative to RSCFed on 33 classes (84.2\%). Of the six classes where AgriSSFL underperforms RSCFed, five are common or mid-frequency classes with small absolute losses ($|\Delta| \leq 0.056$; Target Spot, at $\Delta=-0.130$, is the largest); the sole rare-class exception is \emph{Tomato mosaic virus} ($n=23$, $\Delta=-0.056$), where the extremely small local sample count likely limits the reliability of the per-class confidence estimate in Eq.~\eqref{eq:pbar} itself, a limitation we return to in Section~\ref{sec:discussion}.
\subsection{Convergence Behavior}
\label{sec:convergence_results}

\begin{figure}[h]
\centering
\includegraphics[width=\textwidth]{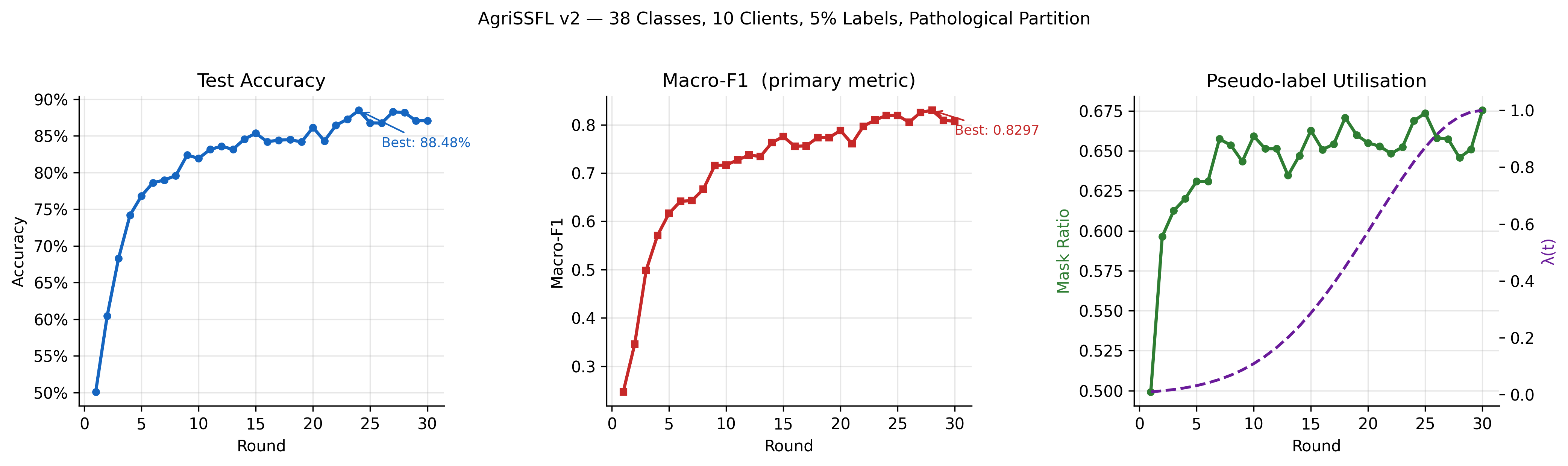}
\caption{AgriSSFL convergence: test accuracy, macro-F1, and pseudo-label mask ratio vs.\ communication round.}
\label{fig:convergence}
\end{figure}

Figure~\ref{fig:convergence} shows accuracy, macro-F1, and pseudo-label mask ratio across training rounds. AgriSSFL's best accuracy ($0.8848$) is reached at round 24, while best macro-F1 ($0.8297$) is reached slightly later at round 28 — the two metrics do not peak simultaneously, consistent with macro-F1 continuing to benefit from rare-class recovery in later rounds even as overall accuracy plateaus. The mean pseudo-label mask ratio rises steadily across training (Fig.~\ref{fig:convergence}, right panel) in tandem with the Gaussian ramp-up schedule of Eq.~\eqref{eq:rampup}, indicating that the adaptive thresholds progressively admit more unlabeled samples as per-class confidence estimates stabilize, rather than saturating early and stagnating.

\subsection{Robustness Across Heterogeneity Regimes}
\label{sec:robustness}

To assess whether AgriSSFL's advantage is specific to the pathological partitioning of Section~\ref{sec:partition_setup} or generalizes across heterogeneity regimes, we additionally evaluate under a milder, Dirichlet-simulated non-IID setting (concentration $\alpha=0.1$) on a 15-class subset of PlantVillage with natural (non-imposed) class imbalance ($\approx$21:1), 5 clients, and 3\% labeled data. Table~\ref{tab:robustness} summarizes both regimes.

\begin{table*}[h]
\centering
\caption{AgriSSFL vs.\ RSCFed across two distinct heterogeneity regimes.}
\label{tab:robustness}
\begin{tabular}{lcccc}
\toprule
& \multicolumn{2}{c}{\textbf{Dirichlet ($\alpha{=}0.1$), 15 cls.}} & \multicolumn{2}{c}{\textbf{Pathological, 38 cls.}} \\
\textbf{Method} & Accuracy & Macro-F1 & Accuracy & Macro-F1 \\
\midrule
RSCFed            & 0.8847 & 0.8468 & 0.8318 & 0.6318 \\
AgriSSFL (ours)   & 0.8953 & 0.8727 & 0.8848 & \textbf{0.8297} \\
\midrule
$\Delta$ (ours $-$ RSCFed) & $+$0.0106 & $+$0.0259 & $+$0.0530 & $+$0.1979 \\
\bottomrule
\end{tabular}
\end{table*}

AgriSSFL outperforms RSCFed under both regimes, but the margin widens substantially as heterogeneity sharpens from mild Dirichlet skew to pathological few-class partitioning ($+0.0259$ vs.\ $+0.1979$ macro-F1). This is consistent with our central hypothesis: the adaptive threshold's contribution is proportional to the severity of the class-confidence disparity induced by data heterogeneity, and its advantage is therefore most pronounced precisely in the realistic, adversarial regime our method targets.

\subsection{Component Contribution Analysis}
\label{sec:ablation}

RSCFed differs from AgriSSFL in two respects simultaneously: it uses a fixed threshold in place of Eq.~\eqref{eq:threshold}, \emph{and} standard sample-weighted FedAvg in place of the similarity-weighted aggregation of Eq.~\eqref{eq:agg}. To isolate each component's individual marginal effect, we evaluate two single-component variants under identical data, architecture, and communication budget: \textbf{AgriSSFL-FixedTau}, which disables the adaptive threshold (fixed $\tau=0.95$) while retaining similarity-weighted aggregation, and \textbf{AgriSSFL-FedAvgAgg}, which retains the adaptive threshold while reverting aggregation to standard sample-weighted FedAvg at every round. Table~\ref{tab:ablation} reports both aggregate and starved-class-specific outcomes.

\begin{table}[h]
\centering
\caption{Component-wise ablation, isolating the marginal contribution of each proposed mechanism against RSCFed (neither component).}
\label{tab:ablation}
\begin{tabular}{lcc}
\toprule
\textbf{Variant} & \textbf{Accuracy} & \textbf{Macro-F1} \\
\midrule
RSCFed (neither component)                              & 0.8318 & 0.6318 \\
AgriSSFL-FixedTau (adaptive $\to$ fixed $\tau$)          & \textbf{0.9011} & 0.8104 \\
AgriSSFL-FedAvgAgg (similarity $\to$ standard FedAvg)    & 0.8751 & 0.7906 \\
\textbf{AgriSSFL (both components)}                      & 0.8848 & \textbf{0.8297} \\
\bottomrule
\end{tabular}
\end{table}

The starved-class breakdown resolves the apparent ambiguity left by aggregate macro-F1 alone. AgriSSFL-FixedTau achieves the highest aggregate accuracy and macro-F1 of all four configurations, yet recovers only one of the six classes that fail completely under fixed thresholding — its aggregate gain is driven almost entirely by improved performance on the 32 classes RSCFed already handles adequately, via more stable client aggregation under pathological partitioning, rather than by addressing the starvation mechanism itself (Section~\ref{sec:problem}). Conversely, AgriSSFL-FedAvgAgg — adaptive thresholding with \emph{no} aggregation improvement — recovers five of six starved classes despite lower aggregate macro-F1 than FixedTau, directly attributing rare-class recovery to the adaptive threshold rather than to aggregation. Only the full AgriSSFL configuration recovers all six.

\begin{figure}[t]
    \centering
    \includegraphics[width=\linewidth]{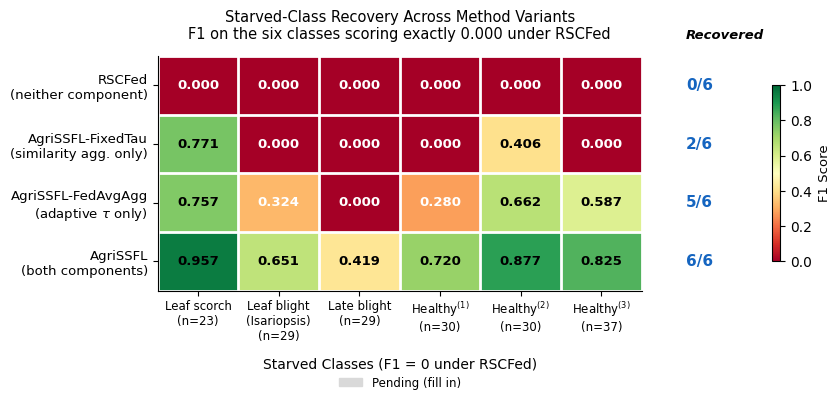}
    \caption{Ablation study evaluating starved-class recovery across different method variants on six zero-performing classes under RSCFed.}
    \label{fig:ablation_study}
\end{figure}

As illustrated in Fig.~\ref{fig:ablation_study}, our proposed AgriSSFL framework successfully recovers all 6 starved classes, significantly outperforming individual component baselines by achieving substantial F1-score improvements across all highly-imbalanced categories.

This disentangles the two components' roles precisely: \emph{the adaptive threshold is the mechanism responsible for the starvation-recovery result that motivates this paper} (Section~\ref{sec:starvation_results}), while similarity-weighted aggregation acts as a complementary stabilizer that improves aggregate performance and closes the final starved class, but would not by itself resolve the failure mode we set out to address. We therefore report AgriSSFL's full configuration as our primary method throughout this paper — not AgriSSFL-FixedTau's marginally higher aggregate score — because aggregate macro-F1 alone does not capture the class-wise behavior our central claim depends on, and optimizing for it in isolation would have obscured exactly the failure mode in Table~\ref{tab:rare_class} that this work identifies and resolves.

\section{Comparison with the State of the Art}
\label{sec:sota_comparison}

Section~\ref{sec:related} positioned AgriSSFL against prior work by mechanism (Table~\ref{tab:related_comparison}). This section addresses the natural follow-up question directly: how do AgriSSFL's numbers compare against those reported in the existing federated learning and semi-supervised learning literature? We answer this in two parts first explaining why a naive juxtaposition of reported numbers across papers would be scientifically misleading here, and then providing the comparison that \emph{is} valid.

\subsection{Why Cross-Paper Numeric Comparison Is Not Meaningful Here}
\label{sec:why_not_direct}

RSCFed \citep{liang2022rscfed}, the FSSL method most architecturally related to ours, reports results exclusively on SVHN, CIFAR-100, and ISIC-2018 — natural-image and medical-imaging benchmarks, evaluated under a setting where one client holds fully-labeled data and the remaining nine hold fully-unlabeled data, using a simple CNN or ResNet-18 backbone over up to 1{,}000 communication rounds. None of these conditions match our setting: agricultural leaf imagery, MobileNetV2 backbone, 5\% labeled data distributed \emph{across all} clients rather than concentrated in one, pathological class-restricted partitioning, imposed long-tailed imbalance, and a 30-round communication budget consistent with realistic field deployment. Reporting RSCFed's published ISIC-2018 accuracy alongside our PlantVillage macro-F1 in a single table would imply a controlled comparison that does not exist; the difference in numbers would reflect dataset and protocol divergence at least as much as method quality.

The same caveat applies, in the opposite direction, to recently published FL-for-agriculture systems. AGRIFOLD \citep{piccialli2025agrifold}, for instance, is a concurrent 2025 federated framework for leaf disease detection that additionally integrates a web-sourced treatment-recommendation component; however, its reported evaluation like the majority of the FL-agriculture literature surveyed in Section~\ref{sec:related} — assumes fully or majority-labeled client data and does not report performance under the joint stress of extreme label scarcity, pathological non-IID partitioning, and long-tailed class imbalance considered here. Directly comparing our 5\%-labeled, pathologically-partitioned macro-F1 against a fully-supervised accuracy figure from a different dataset split would flatter neither method fairly.

For this reason, we adopt the methodologically stricter approach recommended for federated learning benchmarking \citep{hsu2019measuring}: rather than importing externally reported numbers, we \emph{reimplement} the closest prior method (RSCFed) under \emph{identical} architecture, data, partition, and communication budget as AgriSSFL (Section~\ref{sec:baselines}), so that the comparison in Table~\ref{tab:main_results} isolates the contribution of our proposed components rather than confounding it with unrelated differences in dataset, backbone, or protocol.

\subsection{Positioning Within the Federated Semi-Supervised Learning Literature}
\label{sec:positioning_fssl}

Within FSSL specifically, FedMatch \citep{jeong2021federated} and RSCFed \citep{liang2022rscfed} both retain a single fixed pseudo-labeling threshold inherited from FixMatch \citep{sohn2020fixmatch}; our controlled reimplementation (Table~\ref{tab:main_results}, Table~\ref{tab:rare_class}) shows this design choice produces complete failure (F1$=0$) on six of thirty-eight classes under realistic agricultural heterogeneity — a failure mode not visible under the relatively milder heterogeneity conditions ($\alpha \geq 0.3$ Dirichlet, or fully-labeled/fully-unlabeled client splits) under which these methods were originally validated. Centralized adaptive-thresholding methods, FlexMatch \citep{zhang2021flexmatch} and FreeMatch \citep{wang2023freematch}, establish that class-wise threshold adaptation is beneficial in principle, but neither operates under communication constraints, non-IID client partitioning, or the privacy restrictions that motivate FL in the first place — their thresholds are computed from a globally-visible training distribution unavailable in our setting. AgriSSFL is, to our knowledge, the first method to combine per-class adaptive thresholding with a communication-free robust aggregation rule, evaluated jointly under label scarcity, pathological partitioning, and long-tailed imbalance — the specific combination absent from all methods surveyed in Table~\ref{tab:related_comparison}.

\subsection{Positioning Within the Federated Agriculture Literature}
\label{sec:positioning_agri}

Broader surveys of FL applied to plant disease diagnosis \citep{durrant2022role, zalik2023review} similarly report that the large majority of existing agricultural FL systems assume fully-labeled or majority-labeled local data, with semi-supervised or label-scarce federated settings remaining comparatively unexplored. Where label scarcity is addressed in the plant-disease literature, it is typically through few-shot or domain-adaptation techniques evaluated in the \emph{centralized} setting rather than under federated communication and privacy constraints. AgriSSFL's contribution is therefore best understood as filling a specific, verifiable intersection — federated, semi-supervised, class-imbalance-aware, and evaluated under adversarial (pathological) client heterogeneity — rather than as a claim of superiority over any single prior system evaluated under different conditions.

\section{Discussion and Limitations}
\label{sec:discussion}

We discuss five aspects of AgriSSFL's design and evaluation that bound the scope of our claims, each addressed transparently rather than deferred silently, consistent with the honest reporting of the ablation interaction in Section~\ref{sec:ablation}.

\subsection{Imposed Long-Tail Distribution and Dataset Scope}
\label{sec:disc_dataset}

The primary evaluation in this paper imposes a long-tailed distribution ($\rho=10.0$) via subsampling from a source dataset that is, in its original form, artificially class-balanced through augmentation (Section~\ref{sec:dataset}). This is a deliberate, disclosed experimental design choice rather than a naturally observed imbalance, and we do not claim the specific ratio $\rho=10.0$ reflects any particular region's true disease prevalence distribution. The robustness analysis of Section~\ref{sec:robustness}, evaluated on a separate 15-class subset with \emph{naturally occurring} imbalance ($\approx$21:1, no imposed subsampling), partially addresses this concern by confirming AgriSSFL's advantage persists — though at a smaller margin — under real rather than synthetic imbalance. We additionally attempted evaluation on PlantDoc, a smaller ($n{=}2{,}340$) field-condition dataset with naturally imbalanced classes, but found that its scale was insufficient to support reliable conclusions under our pathological partitioning regime: with only 3--5 clients and roughly 100 labeled samples per client, results across independent runs were within the noise margin of one another, and RSCFed marginally outperformed AgriSSFL on raw accuracy despite AgriSSFL retaining a macro-F1 advantage. We report this honestly rather than omitting it: a properly powered second dataset — larger than PlantDoc, ideally with naturally occurring rather than imposed imbalance — is necessary before AgriSSFL's advantage can be considered dataset-independent, and we identify this as the most important direction for follow-up validation.

\subsection{The Sub-Additive Component Interaction}
\label{sec:disc_ablation}

The ablation study (Table~\ref{tab:ablation}) revealed that AgriSSFL's two components do not combine additively: similarity-weighted aggregation alone (AgriSSFL-FixedTau) achieves the highest aggregate macro-F1 of any variant, yet recovers only one of six starved classes, while the adaptive threshold alone (AgriSSFL-FedAvgAgg) recovers five of six starved classes at a lower aggregate score, and the full method recovers all six at an intermediate aggregate score. We interpret this as evidence that the adaptive threshold increases pseudo-label volume specifically on clients holding rare classes — precisely the clients whose gradient updates are structurally most divergent from the cross-client consensus under pathological partitioning (Section~\ref{sec:problem}) — and that this increased local signal, while necessary for starvation recovery, is also partially penalized by the similarity-weighted aggregation rule that was designed independently to down-weight divergent updates. This is not a flaw discovered after the fact so much as an emergent interaction between two mechanisms designed to solve related but distinct problems (pseudo-label starvation and aggregation instability, respectively); a joint design that accounts for this interaction explicitly for example, by excluding threshold-boosted pseudo-label gradients from the similarity computation, or by scheduling the two mechanisms across different phases of training is a concrete direction for future work that this ablation makes newly visible.

\subsection{Privacy Guarantees}
\label{sec:disc_privacy}

AgriSSFL, like standard FedAvg, ensures that raw client images never leave local devices; however, we do not provide a formal differential-privacy guarantee on the transmitted model updates themselves. Model updates in federated learning are known to be susceptible to gradient-inversion and membership-inference attacks in the absence of additional protection \citep{blanchard2017machine}, and our similarity-weighted aggregation rule (Eq.~\eqref{eq:agg}) computes pairwise update similarities server-side, which while requiring no additional information beyond what standard FedAvg already receives — does not itself constitute a privacy-enhancing mechanism. Integrating formal $(\epsilon,\delta)$-differential privacy via gradient clipping and calibrated noise injection, or secure aggregation protocols that prevent the server from observing individual client updates at all, are both compatible extensions of AgriSSFL and are necessary before the framework should be considered privacy-preserving in the cryptographic or statistical sense, rather than the narrower data-locality sense demonstrated here.

\subsection{Scale, Backbone, and Hyperparameter Sensitivity}
\label{sec:disc_scale}

Our evaluation uses $N=10$ clients, a single lightweight backbone (MobileNetV2 with an SE block), and threshold bounds ($\tau_{\text{base}}, \tau_{\min}, \tau_{\max}$) set to conventional values from the centralized SSL literature \citep{sohn2020fixmatch} rather than tuned via a dedicated sweep. Real agricultural cooperatives may involve substantially more participants than $N=10$, and it remains untested whether the similarity-weighted aggregation rule's $O(N \cdot |\theta|)$ server-side cost, or the stability of the cosine-similarity consensus direction itself, holds at larger client counts. Likewise, all experiments use a single backbone architecture selected for edge feasibility (Section~\ref{sec:arch}); we have not evaluated whether the adaptive threshold's benefit generalizes to larger vision backbones or transformer-based architectures, where per-class confidence calibration may behave differently. We view both as important, tractable extensions rather than threats to the core claim, which concerns the pseudo-label thresholding and aggregation mechanisms independent of backbone choice.

\subsection{Threshold Reliability on Extremely Small Local Pools}
\label{sec:disc_threshold_reliability}

The adaptive threshold (Eq.~\eqref{eq:threshold}) estimates per-class confidence $\bar{p}_c^{(i,t)}$ from a client's local unlabeled pool each round. For the rarest classes in our long-tailed construction (as few as 18--30 test-set samples, implying comparably few local unlabeled samples per client), this estimate is computed from a small sample and is consequently noisier than for common classes. We believe this explains the one case in our per-class analysis (Table~\ref{tab:rare_class}) where AgriSSFL underperforms RSCFed on a rare class (\emph{Tomato mosaic virus}, $n=23$, $\Delta=-0.056$): an unreliable local confidence estimate can occasionally produce a miscalibrated threshold in either direction. A confidence weighted or multi-round smoothed estimate of $\bar{p}_c^{(i,t)}$ — rather than the single-round estimate used here may improve reliability specifically in this small-sample regime, and we flag this as a natural refinement rather than a change to the core mechanism.

\section*{Code and Data Availability}
\label{sec:code_availability}

The full implementation of AgriSSFL, including data partitioning, adaptive threshold estimation, similarity-weighted aggregation, all baseline reimplementations, and evaluation scripts used to produce every table and figure in this paper, is publicly available at:
\begin{center}
\url{https://github.com/MahirHossain12/LongTail-AgriFL}
\end{center}
The long-tailed PlantVillage partition (Section~\ref{sec:dataset}) is derived from the publicly available augmented PlantVillage dataset \citep{mohanty2016using}; partition indices and the fixed random seed used to reproduce it exactly are included in the repository.

\bibliographystyle{elsarticle-num}
\bibliography{sample}

\end{document}